%% file: main.tex
\documentclass[10pt,twocolumn,letterpaper]{article}

\usepackage[pagenumbers]{cvpr}
\input{preamble}

\definecolor{cvprblue}{rgb}{0.21,0.49,0.74}
\usepackage[pagebackref,breaklinks,colorlinks,allcolors=cvprblue]{hyperref}

\def\confName{CVPR}
\def\confYear{2027}

\title{GeoSCORE: Geometry-Aware Scoring for Structured Visual Prediction\\in Large Multimodal Models}

\author{
Thanh-Dat Truong$^{1}$, Huu-Thien Tran$^{1}$, Nemanja Djuric$^{2}$, Marios Savvides$^{3}$, Khoa Luu$^{1}$\\
$^{1}$CVIU Lab, University of Arkansas, USA \quad
$^{2}$Aurora Innovation, Inc.\\
$^{3}$Carnegie Mellon University, USA  \\
\tt\small \{tt032, ht035, khoaluu\}@uark.edu, ndjuric@aurora.tech, marioss@andrew.cmu.edu\\
\small{\url{http://uark-cviu.github.io/projects/GeoSCORE}}
\vspace{-4mm}
}

\begin{document}
\maketitle
\input{sec/0_abstract}
\input{sec/1_introduction}

\input{sec/2_related_work}

\input{sec/3_method}

\input{sec/4_experiment}

\input{sec/5_conclusion}

{
    \small
    \bibliographystyle{ieeenat_fullname}
    \bibliography{references}
}
\input{sec/6_appendix}

\end{document}

%% file: preamble.tex
\usepackage[T1]{fontenc} %

\usepackage{float}

\usepackage{amsthm}

\newtheoremstyle{compactstyle}%
  {6pt}                %
  {3pt}                %
  {\itshape}           %
  {}                   %
  {\bfseries}          %
  {.}                  %
  { .5em}              %
  {}                   %

\theoremstyle{compactstyle}

\usepackage{url}
\usepackage{footnote}
\usepackage[bottom]{footmisc}
\makeatletter
\g@addto@macro{\UrlBreaks}{\UrlOrds}
\makeatother
\usepackage{makecell}

\usepackage{epsfig}
\usepackage{graphicx}
\usepackage{amsmath}
\usepackage{amssymb}
\usepackage{bbm}
\usepackage{soul}

\usepackage{float}
\usepackage{pifont}%

\usepackage{xspace}

\usepackage{multirow, multicol}
\usepackage{color, colortbl}
\usepackage{booktabs}
\usepackage{algorithm, algpseudocode}
\usepackage{tcolorbox}
\usepackage{tabularx}
\usepackage{arydshln}
\usepackage{caption}

\usepackage{dblfloatfix}

\usepackage{tikz}
\usetikzlibrary{bayesnet}
\usetikzlibrary{arrows}
\usepackage{float}

\usepackage{wrapfig}

\definecolor{main}{HTML}{5989cf}    %
\definecolor{sub}{HTML}{cde4ff}     %
\definecolor{greyborder}{HTML}{808080}
\definecolor{lightgrey}{HTML}{D3D3D3}

\tcbset{
    sharp corners,
    colback = white,
    before skip = 0.2cm,    %
    after skip = 0.5cm      %
}                           %

\newtcolorbox{boxA}{
    fontupper = \bf,
    boxrule = 1.5pt,
    colframe = black %
}

\newtcolorbox{boxB}{
    fontupper = \bf\color{main}, %
    boxrule = 1.5pt,
    colframe = main,
    rounded corners,
    arc = 5pt   %
}

\newtcolorbox{boxC}{
    colback = sub, %
    boxrule = 0pt  %
}

\newtcolorbox{boxD}{
    colback = lightgrey, 
    colframe = greyborder, 
    boxrule = 0pt, 
    toprule = 3pt, %
    bottomrule = 3pt %
}

\newtcolorbox{boxE}{
    enhanced, %
    boxrule = 0pt, %
    borderline = {0.75pt}{0pt}{main}, %
    borderline = {0.75pt}{2pt}{sub} %
}

\newtcolorbox{boxF}{
    colback = sub,
    enhanced,
    boxrule = 1.5pt, 
    colframe = white, %
    borderline = {1.5pt}{0pt}{main, dashed} %
}

\newtcolorbox{boxG}{
    enhanced,
    boxrule = 0pt,
    colback = sub,
    borderline west = {1pt}{0pt}{main}, 
    borderline west = {0.75pt}{2pt}{main}, 
    borderline east = {1pt}{0pt}{main}, 
    borderline east = {0.75pt}{2pt}{main}
}

\newtcolorbox{boxH}{
    colback = sub, 
    colframe = main, 
    boxrule = 0pt, 
    leftrule = 6pt %
}

\newtcolorbox{boxI}{
    colback = sub, 
    colframe = main, 
    boxrule = 0pt, 
    toprule = 6pt %
}

\newtcolorbox{boxJ}{
    sharpish corners, %
    colback = sub, 
    colframe = main, 
    boxrule = 0pt, 
    toprule = 4.5pt, %
    enhanced,
    fuzzy shadow = {0pt}{-2pt}{-0.5pt}{0.5pt}{black!35} %
}

\newtcolorbox{boxK}{
    sharpish corners, %
    boxrule = 0pt,
    toprule = 4.5pt, %
    enhanced,
    fuzzy shadow = {0pt}{-2pt}{-0.5pt}{0.5pt}{black!35} %
}

\newtcolorbox{boxL}{
    fontupper = \color{main},
    rounded corners,
    arc = 6pt,
    colback = sub, 
    colframe = main!50, 
    boxrule = 0pt, 
    bottomrule = 4.5pt 
}

\newtcolorbox{boxM}{
    fontupper = \color{white},
    rounded corners,
    arc = 6pt,
    colback = main!80, 
    colframe = main, 
    boxrule = 0pt, 
    bottomrule = 4.5pt,
    enhanced,
    fuzzy shadow = {0pt}{-3pt}{-0.5pt}{0.5pt}{black!35}
}

\newcommand{\E}{\mathbb{E}}

\usepackage[T1]{fontenc}
\usepackage[utf8]{inputenc}
\usepackage[letterpaper,left=0.8125in,right=0.8125in,top=1in,textheight=8.875in,columnsep=0.3125in]{geometry}
\usepackage{amsmath,amssymb,amsthm,mathtools}
\usepackage{graphicx,booktabs,array,tabularx,multirow}
\usepackage[dvipsnames]{xcolor}
\usepackage{microtype}
\usepackage[numbers,sort&compress]{natbib}
\usepackage[font=small,labelfont=bf,labelsep=period]{caption}
\usepackage{algorithm}
\usepackage{algpseudocode}
\usepackage{enumitem}
\usepackage{placeins}
\usepackage[hyphens]{url}
\usepackage{mathrsfs}
\usepackage{tabularx}
\usepackage{array}

\newcolumntype{Y}{>{\centering\arraybackslash}X}
\newcolumntype{C}[1]{>{\centering\arraybackslash}m{#1}}

\newtheoremstyle{paperresult}{5pt}{5pt}{\itshape}{} {\bfseries}{.}{0.45em}{}
\theoremstyle{paperresult}
\newtheorem{proposition}{Proposition}
\newtheorem{theorem}{Theorem}
\newtheorem{lemma}{Lemma}
\newtheorem{corollary}{Corollary}

\definecolor{linkblue}{RGB}{41,104,139}
\definecolor{placeholdergray}{gray}{0.95}
\definecolor{draftred}{RGB}{153,38,38}
\definecolor{mygreen}{RGB}{50,168,82}
\definecolor{myred}{RGB}{213, 94, 0}

\theoremstyle{definition}

\newcommand{\method}{\textsc{GeoSCORE}\xspace}

\newcommand{\Y}{\mathcal Y}
\newcommand{\Sset}{\mathcal S}
\newcommand{\V}{\mathcal V}
\newcommand{\HH}{\mathcal H}
\newcommand{\D}{\mathcal D}
\newcommand{\Risk}{R_d}
\newcommand{\Sc}{\mathcal{L}_d}
\newcommand{\Excess}{\varepsilon_d}
\newcommand{\ind}{\mathbf 1}
\newcommand{\norm}[1]{\left\lVert#1\right\rVert}
\newcommand{\ip}[2]{\left\langle#1,#2\right\rangle}

\DeclareMathOperator*{\argmin}{arg\,min}

\newcommand{\sg}{\operatorname{sg}}
\newcommand{\para}[1]{\noindent\textbf{#1}\ }

%% file: sec/0_abstract.tex
\begin{abstract}

Structured visual prediction in Large Multimodal Models (LMMs) is increasingly formulated as autoregressive token generation. While this formulation provides a unified interface for visual learning tasks, exact-token supervision does not explicitly distinguish geometrically similar predictions from distant errors. Moreover, different token sequences may describe the same visual structure, although their likelihood losses differ. This paper presents a new Geometry-aware Scoring (\method) approach to structured visual prediction in LMMs. In particular, we first characterize two limitations of sequence cross-entropy in LMMs: (1) geometric indifference at fixed target likelihood and (2) sensitivity to equivalent serializations under the geometric loss $d(g(s),g(s^*))$, where $g$ decodes sequences into visual structures and $d$ measures their geometric discrepancy.
To address these limitations, we introduce a \method objective that matches the mean geometric representation of decoded predictions to that of the annotation. Our theoretical analysis establishes representation invariance, an excess-score identity characterizing agreement in expected task-loss profiles, and a geometric tolerance bound for metric losses. Additionally, we derive an unbiased autoregressive gradient estimator to optimize our \method without differentiating through discrete decoding. Our experiments on visual grounding, referring object pointing, and keypoint localization benchmarks have shown the State-of-the-Art (SOTA) performance of our approach.

\end{abstract}

%% file: sec/1_introduction.tex
\begin{figure}[t]
\centering
\includegraphics[width=\linewidth]{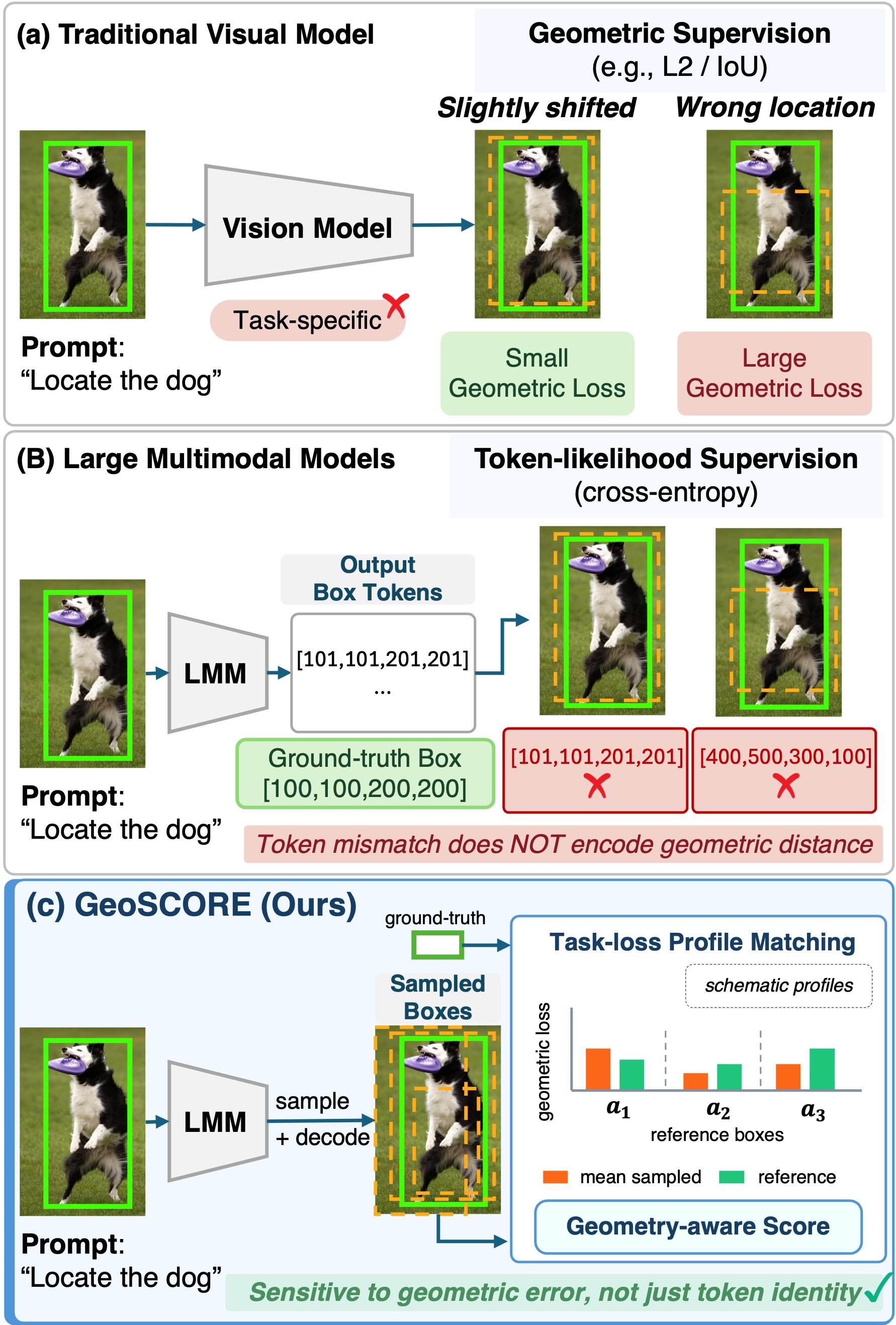}
\vspace{-6mm}
\caption{\textbf{Our Geometry-Aware approach to Structured Visual Prediction in LMMs.} Sequence likelihood evaluates an annotated serialization. Our \method\ instead scores the distribution of decoded structures under the task geometry. Our approach separates valid output support from geometry-aware supervision, while retaining standard autoregressive inference.}
\label{fig:motivation}
\vspace{-6mm}
\end{figure}

\vspace{-6mm}
\section{Introduction}
\label{sec:intro}

Autoregressive visual models have shown that several visual learning tasks can share a sequence-generation interface~\cite{chen2022pix2seq,chen2022unified,zhu2022seqtr,truong2026phi, liu2024visual, liu2024improved, liu2024llavanext, bai2023qwen, li2022blip, li2023blip, deitke2025molmo, nguyen2024insect}. In this setting, bounding boxes, object points, and keypoint locations are serialized into discrete tokens. Then, the large multimodal models (LMMs) can produce a task-dependent sequence conditioned on an image and a textual instruction, without requiring a separate output head for every visual representation. However, a shared token interface does not imply that exact-token supervision captures the \textit{geometric relationships} these tasks require. In real-world spatial prediction, output quality depends on the visual structure reconstructed from the entire sequence, not on the identity of any single symbol.

For example, as shown in Figure~\ref{fig:motivation}, consider a grounding annotation represented by the box $[100,100,200,200]$. A prediction of $[\color{mygreen}{101},{\color{mygreen}101},\color{mygreen}{201},\color{mygreen}{201}]$ is geometrically close to the annotation, whereas a distant box may identify an unrelated region. 
At a fixed probability of the annotated sequence, the cross-entropy objective does not distinguish how the remaining probability is allocated among these alternatives. This observation does not imply that autoregressive tokens are independent or that likelihood learning cannot recover spatial relationships. Rather, it identifies a mismatch between the information explicitly used by the training objective and the geometric severity of its remaining errors.

\noindent
\textbf{Primary Challenges.}
Structured visual generation presents two challenges. First, \textbf{\textit{Geometric Tolerance}} requires supervision to reflect how an error affects the complete prediction. For example, the same horizontal displacement can substantially reduce IoU for a narrow box but have little effect on a wide one. Second, \textbf{\textit{Representation Equivalence}} requires equivalent outputs to receive the same geometric loss. When a prompt asks for two pedestrians, listing their boxes in either order yields the same detection set. Detectors, e.g., DETR~\cite{carion2020detr}, address both challenges through geometric box losses and order-invariant bipartite matching. In contrast, an LMM trained with cross-entropy on a single reference sequence can penalize an equally valid ordering. Even with a canonical order, cross-entropy assigns the same loss at fixed reference likelihood whether the remaining probability falls on nearby or distant boxes.

\noindent
\textbf{Statement of Work.}
Prior work has explored how LMMs learn and represent spatial coordinates. Distance-aware token supervision gives greater weight to values closer to each annotated coordinate~\cite{chung2026dist2loss}. PolyFormer predicts continuous coordinates through sequential regression~\cite{liu2023polyformer}, while Rex-Omni shares quantized coordinate tokens across box prediction, pointing, and keypoint estimation~\cite{jiang2026rexomni}. VisionLLM~v2 uses task-specific decoders, with Grounding DINO for boxes and UniPose for keypoints~\cite{wu2024visionllm}. However, coordinate-wise distances alone cannot determine the geometric error of the assembled prediction, and a shared token vocabulary alone cannot ensure equal credit for equivalent serializations. Continuous regression and specialized decoders, in turn, require changes to the model’s output representation or prediction heads. These limitations motivate our research question: \textbf{\textit{Can we retain the autoregressive interface while scoring complete visual structures in a way that respects their geometry and treats equivalent serializations equally?}}

To address these challenges, we formulate supervision through $d(g(s),g(s^*))$, where $g$ is a fixed visual decoder and $d$ is a bounded task loss. Our proposed Geometry-Aware Scoring  (\method) approach operates on decoded structures and represents their relationships using the actual task loss. Inspired by proper scoring rules and loss embeddings~\cite{gneiting2007proper,ciliberto2020framework,pacchiardi2024scoring}, we match the expected geometric representation of generated structures to the target representation. We show that our score is invariant to equivalent encodings and recovers the conditional feature mean. 

\noindent
\textbf{Contributions of this Work.}
This work proposes a new \textbf{Geometry-Aware Scoring} (\method) approach to structured visual prediction in LMMs. First, we \textit{formally characterize two limitations of token likelihood}. Predictions with the same target likelihood can differ in geometric error, while sequences that describe the same visual structure can receive different losses. Second, to address these limitations, we \textit{introduce a new \method objective function} that represents each decoded structure by its task losses against a set of reference structures. The objective matches the mean representation of the model's predictions to that of the annotation. We show that the resulting score is invariant to equivalent serializations and derive a geometric tolerance bound when the model assigns probability to a nearby erroneous structure. Third, we \textit{derive a kernel formulation and an unbiased gradient estimator} that allow us to train \method from sampled sequences while retaining the LMM's autoregressive output head. Finally, our experimental results on box prediction, keypoint estimation, and object pointing benchmarks show the effectiveness of our approach.

%% file: sec/2_related_work.tex
\section{Related Work}
\label{sec:related}

\noindent
\textbf{Large Multimodel Models}. Advances in large language models~\cite{achiam2023gpt,bai2023qwen} have driven the development of LMMs across vision-language, video-language, and audio-language domains~\cite{liu2024visual,truong2025directedtokens,lin2023video,hussain2023m}.
Early models advanced cross-modal integration and visual instruction tuning~\cite{alayrac2022flamingo,li2023blip,liu2024visual}, while subsequent architectural and training improvements supported increasingly generalist multimodal capabilities~\cite{li2024llava1vision,bai2023qwenvl,wang2025internvl35,shen2025skyworkr1v3}.
Building on these advances, LMMs have been extended to structured visual prediction, generating bounding boxes, keypoints, and object locations as token sequences conditioned on images and textual instructions~\cite{jiang2026rexomni}.

\noindent\textbf{Autoregressive Visual Prediction.}
Pix2Seq~\cite{chen2022pix2seq} represents detections as sequences of coordinate and category tokens, an interface later extended to segmentation, keypoints, and captioning~\cite{chen2022unified}. For referring-expression grounding, SeqTR~\cite{zhu2022seqtr} generates discrete coordinates for boxes and masks, while PolyFormer~\cite{liu2023polyformer} regresses continuous vertices. Kosmos-2, Shikra, CogVLM, Griffon, and Ferret ground language by generating region coordinates~\cite{peng2023kosmos2,chen2023shikra,wang2024cogvlm,zhan2024griffon,you2024ferret}. Rex-Omni~\cite{jiang2026rexomni} uses dedicated coordinate tokens for detection, pointing, and keypoint prediction. LocateAnything~\cite{wang2026locateanything} predicts each box or point in one parallel step, improving speed and high-IoU localization.

\noindent\textbf{Task-Aware Sequence Learning.}
Reward-augmented maximum likelihood~\cite{norouzi2016raml} uses task rewards to define target distributions over structured outputs. DIST$^2$Loss~\cite{chung2026dist2loss} incorporates geometry at the token level by replacing one-hot targets with distance-aware distributions. Rex-Omni~\cite{jiang2026rexomni} evaluates complete predictions during reinforcement post-training, using geometry-aware rewards to favor accurate localization and discourage duplicate detections. GeoSCORE shares this focus on complete predictions, but scores the distribution over decoded structures through the expected task losses that govern minimum Bayes-risk decisions~\cite{kumar2004mbr}.

\vspace{1mm}
\noindent\textbf{Proper Scores and Structured Loss Embeddings.}
Proper scoring rules provide principled objectives for learning predictive
distributions~\cite{gneiting2007proper}, while loss embeddings connect
task-specific losses with feature-space learning for structured
prediction~\cite{ciliberto2020framework}.
Energy distances relate geometric discrepancies to kernel mean
embeddings under suitable distance conditions~\cite{sejdinovic2013equivalence},
and scoring-rule minimization has been applied to generative
networks~\cite{pacchiardi2024scoring}.

%% file: sec/3_method.tex
\section{The Proposed GeoSCORE Approach}
\label{sec:method}

Given an LMM $\pi_\theta$, let $\D=\{(x_i,s_i^*)\}_{i=1}^n$ be an instruction dataset, where $x=(x_{\mathrm{img}},x_{\mathrm{ins}})$ contains an image and an instruction, and $s^*$ encodes a visual annotation. A fixed decoder $g$ converts a valid token sequence into a structure $y=g(s)$ (\eg, a box, a point, or a keypoint). Our goal is to improve geometric supervision while preserving the autoregressive model. We first identify two limitations of token likelihood, then introduce the geometric representation and learning objective that address them. Finally, we show how the objective is computed and optimized through discrete sequences.
The proofs of our propositions and theorems are provided in the appendix.

\subsection{Limitations of Token Likelihood for Structured Visual Prediction}
\label{sec:limitations}

In autoregressive visual prediction, an annotation is learned as a sequence of categorical tokens. The model likelihood and its teacher-forced cross-entropy (CE) loss are as follows:
\begin{equation}
\footnotesize
\begin{split}
\mathcal L_{\mathrm{CE}}(\pi_\theta,s^*)=-\log\pi_\theta(s^*\mid x), 
\end{split}
\label{eq:ce}
\end{equation}
where $\pi_\theta(s\mid x)=\prod_{t=1}^{|s|}\pi_\theta(s_t\mid s_{<t},x)$. However, visual quality is evaluated on the decoded structure rather than the literal token string. We therefore describe the task as:
\begin{equation}
\footnotesize
\ell_d(s,s^*)=d\big(g(s),g(s^*)\big),
\label{eq:task}
\end{equation}
where $d:\Y\times\Y\rightarrow[0,B]$ is the task loss between two decoded structures, where $B$ is a finite upper bound on the loss, and $d(y,y)=0$ for all $y\in\Y$.

\vspace{1mm}
\noindent\textbf{Geometric Importance of Incorrect Predictions.}
A one-pixel displacement and an unrelated box have different visual consequences. Nevertheless, Eqn.~\eqref{eq:ce} depends only on the probability of the target serialization, not on where the remaining mass is placed. This limitation is formalized as the following propositions.
\begin{proposition}[Geometric Indifference at Fixed Likelihood]
\label{prop:severity}
Fix $s^*$ and valid sequences $s_u,s_v\neq s^*$. For $\rho\in(0,1)$, let $\pi_j=(1-\rho)\delta_{s^*}+\rho\delta_{s_j}$, $j\in\{u,v\}$. Both CE losses equal $-\log(1-\rho)$, whereas
\begin{equation}
\footnotesize
\begin{split}
&\E_{\pi_u}\ell_d(S,s^*)-\E_{\pi_v}\ell_d(S,s^*) \\
&\quad=\rho\big[d(g(s_u),g(s^*))-d(g(s_v),g(s^*))\big].
\end{split}
\label{eq:severity}
\end{equation}
\end{proposition}

\noindent\textbf{Interpretation.}
Proposition~\ref{prop:severity} identifies missing geometric discrimination at the same target likelihood. It does not assert that tokens are independent or that CE cannot learn geometry. Indeed, boundedness gives $\E_\pi\ell_d\leq B(1-\pi(s^*))\leq B\mathcal L_{\mathrm{CE}}$. The limitation is that \textit{equally likely target sequences can coexist with very different geometric errors} (~Fig.~\ref{fig:motivation}).

\vspace{1mm}
\noindent\textbf{Equivalent Structures with Different Serializations.}
In addition to tolerating small errors, supervision should recognize identical decoded outputs. 
For example, 
the sequences $(b_1,b_2)$ and $(b_2,b_1)$ both decode to the same bounding box detection set $\{b_1,b_2\}$. 
However, exact-sequence likelihood does not account for this equivalence.

\begin{proposition}[Equivalent Geometry, Different Likelihood Losses]
\label{prop:serialization}
If $g(s')=g(s^*)$ for some $s'\neq s^*$, then for every $C>0$ there exists a sequence distribution with zero expected task loss but CE loss equal to $C$.
\end{proposition}

\noindent\textbf{Interpretation.}
Proposition~\ref{prop:serialization} shows that an arbitrary serialization can receive a penalty even with the correct decoded predictions. Canonicalization can remove this ambiguity by producing a unique encoding, but it does not address Proposition~\ref{prop:severity}. These limitations motivate supervision that is both \emph{geometry-sensitive} and \emph{invariant to equivalent serializations}.

\subsection{Geometry-Aware Learning over Decoded Structures}
\label{sec:score}

To address these limitations, we propose \method, which supervises the distribution of decoded visual structures in two complementary steps. First, we decode each generated sequence $s$ into a visual structure $y=g(s)$, so equivalent serializations map to the same structure. Second, we define a feature map $\phi_d$ that represents each structure through the task loss $d$. 
As a result, our approach make the geometric objective invariant to equivalent serializations and sensitive to geometric discrepancies.

\noindent\textbf{Separating Validity from Geometric Accuracy.}
A geometric comparison is undefined for a malformed output such as a box containing a non-coordinate token. To make $g$ well-defined, we first restrict generation to valid continuations. Let $\V_x(h)$ contain tokens that preserve an accepted completion of prefix $h$ within the length budget. We use the normalized constrained policy as in Eqn.~\eqref{eq:validity},
\begin{equation}
\footnotesize
\pi_\theta(a\mid h,x)=
\frac{\ind[a\in\V_x(h)]e^{z_\theta(a,h,x)}}
{\sum_{b\in\V_x(h)}e^{z_\theta(b,h,x)}}.
\label{eq:validity}
\end{equation}
\begin{lemma}[Valid output support]
\label{lem:validity}
If the initial prefix admits an accepted completion, every allowed transition preserves this property, and termination is accepted only at valid outputs within the finite budget, then $\Pr_{\pi_\theta}(S\in\Sset_{\mathrm{valid},x})=1$.
\end{lemma}

\noindent\textbf{Interpretation.}
Lemma~\ref{lem:validity} ensures that every supported output admits the geometric comparisons required by our objective. This is a \textit{prerequisite} for addressing Propositions~\ref{prop:severity} and~\ref{prop:serialization}.
For fair comparison, we also use the same constraints for the CE baseline and \method. 

\noindent\textbf{Learning over Structures Rather than Strings.}
To remove the distinction between equivalent serializations, we aggregate their probabilities through the fixed decoder $P_\theta(y\mid x)=\sum_{s:g(s)=y}\pi_\theta(s\mid x)$, where
$P_\theta$ is the model's distribution over visual structures. 

\vspace{1mm}
\noindent\textbf{Representing Geometry through the Task Loss.}
Merely replacing a token by a box or a point does not specify how the learning objective should compare structures. To encode the actual task geometry, we construct a \emph{task-loss profile}. 
Let $\Y=\{a_1,\ldots,a_K\}$ denote the finite set of distinct visual
structures obtained by decoding valid output sequences with $g$.
For each $y\in\Y$, we use the structures $a_i$ as references and assign
them weights $\nu_i>0$ satisfying $\sum_{i=1}^{K}\nu_i=1$.
We define the \emph{task-loss profile map}
$\phi_d:\Y\rightarrow\mathbb{R}^{K}$, which represents
each structure $y$ by its weighted task losses against $K$ reference
structures:
\begin{equation}
\footnotesize
\phi_d(y)
=\big[\sqrt{\nu_i}\,d(a_i,y)\big]_{i=1}^{K}.
\label{eq:profile}
\end{equation}
In Eqn.~\eqref{eq:profile}, each component asks: \emph{How costly would reference prediction $a_i$ be if $y$ were the annotation?} For example, in the detection task, references are boxes and each component measures their discrepancy from $y$.

\vspace{1mm}
\noindent\textbf{Our Proposed Geometry-Aware Objective.}
Matching only the target string (as the CE loss in Eqn.~\eqref{eq:ce}) ignores both the relationships in Eqn.~\eqref{eq:profile} and equivalent geometric encodings. To address this, we match the model's expected geometric representation to the target representation as in Eqn.~\eqref{eq:score},
\begin{equation}
\footnotesize
\begin{split}
\Sc(\pi_\theta,s^*)
&=\norm{\mu_{P_\theta}-\phi_d(y^*)}^{2},\\
\mu_{P_\theta}
&=\E_{S\sim\pi_\theta(\cdot\mid x)}\phi_d(g(S)),
\qquad y^*=g(s^*).
\end{split}
\label{eq:score}
\end{equation}
Eqn.~\eqref{eq:score} is the \emph{our proposed \method objective}. 
Then, we optimize the model parameters through
\begin{equation}
\footnotesize
\theta^*\in\argmin_\theta
\E_{(x,s^*)\sim\D}\Sc\big(\pi_\theta(\cdot\mid x),s^*\big).
\label{eq:training-objective}
\end{equation}
The mean in Eqn.~\eqref{eq:score} averages task-defined features.
The following theorem connects this construction to Proposition~\ref{prop:serialization} and establishes what geometric information the model learns at the population level, using the scoring-rule identity~\cite{gneiting2007proper,pacchiardi2024scoring}.

\begin{theorem}[Representation Invariance and Geometric Consistency]
\label{thm:proper}
Let $\phi_d$ be fixed with finite second moments. We define $\mathcal E_d(P;Q)=\E_{Y\sim Q}\Sc(P,Y)$, where $Q$ is the true conditional structure distribution. Equivalent target serializations and sequence distributions with the same decoded distribution receive the same score. Moreover,
\begin{equation}
\footnotesize
\begin{split}
\Excess(P,Q)
&:=\mathcal E_d(P;Q)-\mathcal E_d(Q;Q) = \norm{\mu_P-\mu_Q}^{2}\geq0.
\end{split}
\label{eq:proper}
\end{equation}
For the profile in Eqn.~\eqref{eq:profile}, this excess is exactly
\begin{equation}
\footnotesize
\Excess(P,Q)=\sum_i\nu_i
\big[\Risk(a_i;P)-\Risk(a_i;Q)\big]^2,
\label{eq:profile-guarantee}
\end{equation}
where $\Risk(a;P)=\E_{Y\sim P}d(a,Y)$.
\end{theorem}

\noindent\textbf{Interpretation.}
Theorem~\ref{thm:proper} resolves the ambiguity in Proposition~\ref{prop:serialization} by making the score depend only on the decoded structures. Suppose the model always predicts the correct structure $y^*$ but can express it through several token sequences. Then its decoded distribution is the point mass $\delta_{y^*}$, so $\mu_P=\phi_d(y^*)$ and $\Sc(P,y^*)=0$. This holds however the model divides probability among the equivalent sequences. Cross-entropy, in contrast, can be large if the annotated sequence receives little probability.
Eqn.~\eqref{eq:profile-guarantee} explains what \method{} learns about geometry. For each reference structure, it compares the expected task loss under the model distribution $P$ with that under the true distribution $Q$. The excess score is zero exactly when these expected losses agree for every reference. The next corollary connects this result to Proposition~\ref{prop:severity} by showing how the score responds to the magnitude of a geometric error.

\vspace{1mm}
\noindent\textbf{Tolerance to Geometric Errors.}
Proposition~\ref{prop:severity} assigns the same CE loss to forecasts with the same incorrect probability $\rho$, regardless of their geometric error. To examine our objective on the same construction, let $P_\rho=(1-\rho)\delta_y+\rho\delta_z$. The following result relates its score to the discrepancy of the erroneous decoded structure $z$ from the target $y$.

\begin{corollary}[Geometric Tolerance of the Task-loss Profile]
\label{cor:tolerance}
If $d$ is a metric and $y\neq z$, the profile score satisfies
\begin{equation}
\footnotesize
\begin{split}
\rho^2\big[\nu(y)+\nu(z)\big]d(y,z)^2
&\leq\Sc(P_\rho,y) \leq\rho^2d(y,z)^2.
\end{split}
\label{eq:tolerance}
\end{equation}
\end{corollary}

\noindent\textbf{Interpretation.}
Corollary~\ref{cor:tolerance} addresses Proposition~\ref{prop:severity} under its stated metric assumption. At the same incorrect probability $\rho$, CE is constant, whereas the \method bound depends explicitly on $d(y,z)$. The upper bound makes the score small for a small displacement, and the positive lower bound prevents a distinct erroneous structure from receiving zero score under full reference coverage. This supplies geometric tolerance without treating every non-target sequence as an unrelated category. As a result, Theorem~\ref{thm:proper} handles \emph{equivalent geometry} in Proposition~\ref{prop:serialization}, while this corollary handles \emph{nearby but different geometry} in Proposition~\ref{prop:severity}. 

\begin{figure*}[t]
\centering
\includegraphics[width=\linewidth]{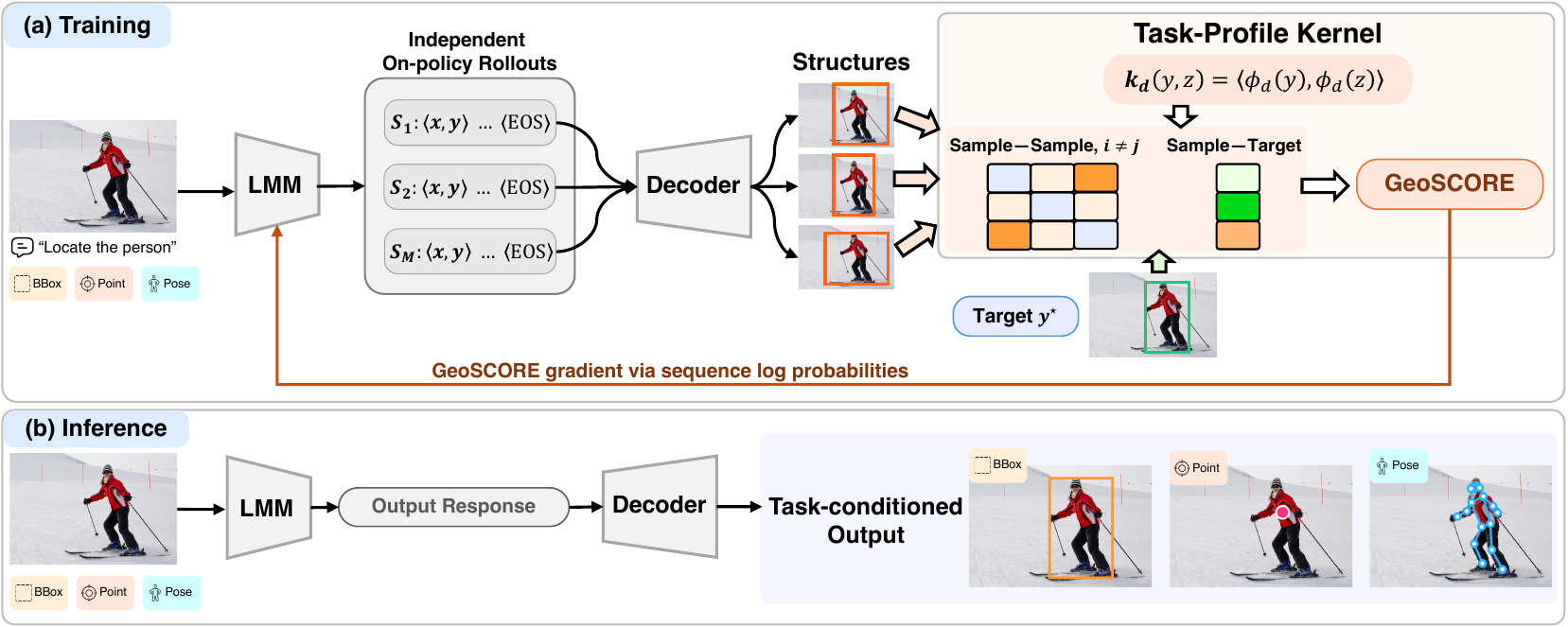}
\vspace{-7mm}
\caption{\textbf{Our proposed GeoSCORE learning approach.} The task loss $d$ defines geometric comparisons, while $g$ identifies equivalent serializations. A single distributional score is optimized using sampled complete structures. 
}
\vspace{-5mm}
\label{fig:framework}
\end{figure*}

\subsection{Computing GeoSCORE from the Task Loss}
\label{sec:computation}

To compute the proposed GeoSCORE objective, this section presents two complementary constructions. First, a general task-loss profile applicable to arbitrary bounded task losses, and second, a reference-free construction that enables more efficient computation when the task loss admits a compatible distance embedding. 
In general, $\phi_d(y)$ contains one weighted task-loss entry per reference structure. The number of attainable boxes or points can be combinatorially large, so explicitly storing this profile and its model mean is impractical. To compute Eqn.~\eqref{eq:score} without forming the full vectors, we express it using inner products and evaluate the resulting kernel. We define $k_d(y,z)=\ip{\phi_d(y)}{\phi_d(z)}$. Then, expanding Eqn.~\eqref{eq:score} gives:
\begin{equation}
\footnotesize
\begin{split}
\Sc(P,y^*)={}&\E_{Y,Y'\sim P}k_d(Y,Y')-2\E_{Y\sim P}k_d(Y,y^*)+k_d(y^*,y^*).
\end{split}
\label{eq:kernel-score}
\end{equation}
where $Y, Y'$ are two independently sampled decoded structures.
Then, we next give the constructions of $k_d$ from $d$.

\noindent\textbf{General Construction of Task-Loss Profiles.}
For the task-loss profile in Eqn.~\eqref{eq:profile}, the kernel is
$k_d(y,z)=\E_{A\sim\nu}\big[d(A,y)d(A,z)\big]$,
where $A$ is a reference structure sampled from $\nu$.
Therefore, we can estimate the kernel by averaging these loss products over sampled references, avoiding explicit construction of the full profile vector.
Substituting this kernel into Eqn.~\eqref{eq:kernel-score} gives:
\begin{equation}
\footnotesize
\begin{split}
\Sc(P,y^*)
=\E_{A\sim\nu}\Big[
\big(\E_{Y\sim P}d(A,Y)-d(A,y^*)\big)^2
\Big].
\end{split}
\label{eq:profile-score}
\end{equation}
The quantity $\E_{Y\sim P}d(A,Y)$ measures its average discrepancy from model predictions, while $d(A,y^*)$ measures its discrepancy from the annotated references.
The score penalizes the squared difference between these quantities across references, making supervision depend on the geometric relationships measured by $d$.
In practice, we sample $R$ reference structures $A$ to estimate the task-compatible kernel.

\noindent\textbf{Reference-Free Construction with Euclidean Distances.}
\label{sec:energy}
For visual structures with a fixed coordinate correspondence, we can compute the geometric score directly using Euclidean distances.
Let $c(y)$ denote the coordinate vector of a decoded structure $y$ (\eg, for bounding box, this vector contains its corner coordinates). 
We consider the Euclidean task loss $d(y,z)=\norm{c(y)-c(z)}_2$.
This loss admits a feature map $\phi_d:\Y\rightarrow\mathcal H$ satisfying
\begin{equation}
\footnotesize
d(y,z)=\norm{\phi_d(y)-\phi_d(z)}_{\mathcal H}^{2},
\label{eq:distance-embedding}
\end{equation}
where $\mathcal H$ is a Hilbert feature space~\cite{sejdinovic2013equivalence}.
Here, $\phi_d$ represents each complete visual structure so that squared distances in the feature space reproduce its Euclidean coordinate discrepancy.
Using this representation in Eqn.~\eqref{eq:score} gives the following computation directly in terms of $d$.

\begin{lemma}[Direct Computation of Our Geometric Score]
\label{lem:energy}
Under Eqn.~\eqref{eq:distance-embedding}, the score in Eqn.~\eqref{eq:score} is exactly
\begin{equation}
\footnotesize
\begin{split}
\Sc(P,y^*)
={}&\E_{Y\sim P}d(Y,y^*)-\frac12\E_{Y,Y'\sim P}d(Y,Y').
\end{split}
\label{eq:energy}
\end{equation}
It satisfies the excess-score identity in Theorem~\ref{thm:proper}.
Moreover, for $P_\rho=(1-\rho)\delta_y+\rho\delta_z$, it obeys
$\Sc(P_\rho,y)=\rho^2d(z,y)$.
\end{lemma}
Here, $Y$ and $Y'$ are independent complete predictions for the same input.
The first term measures their expected coordinate discrepancy from the annotation.
The second subtracts half the expected distance between two predictions, as required by the mean-matching objective.
Both terms are evaluated directly from coordinate vectors, allowing $\phi_d$ to remain implicit during training.

\noindent\textbf{Interpretation.}
Lemma~\ref{lem:energy} shows that the reference-free construction retains the intended responses to Propositions~\ref{prop:severity} and~\ref{prop:serialization}. For the two-point forecasts in Proposition~\ref{prop:severity}, the exact identity $\Sc(P_\rho,y)=\rho^2d(z,y)$ makes a closer visual structure receive a smaller score at the same $\rho$. Since this is Eqn.~\eqref{eq:score} with a distance embedding, Theorem~\ref{thm:proper} also preserves its invariance to equivalent serializations, addressing Proposition~\ref{prop:serialization}.

\input{tables/referring_object_detection}

\subsection{Autoregressive Optimization}
\label{sec:optimization}
Our geometric score acts on discrete sampled structures, so ordinary backpropagation through the token choices or decoder $g$ is unavailable. To optimize Eqn.~\eqref{eq:score} without replacing the LMM head, we apply a likelihood-ratio gradient to its kernel form~\cite{williams1992reinforce}. Drawing $M\geq2$ independent on-policy sequences and setting $Y_i=g(S_i)$, we define
\begin{equation}
\footnotesize
\begin{split}
\alpha_i&=\frac{1}{M-1}\sum_{j\neq i}k_d(Y_i,Y_j)-k_d(Y_i,y^*).
\end{split}
\label{eq:coefficient}
\end{equation}
Then, the resulting gradient estimate is
\begin{equation}
\footnotesize
\widehat G=\frac{2}{M}\sum_{i=1}^{M}\alpha_i \nabla_\theta\log\pi_\theta(S_i\mid x).
\label{eq:gradient}
\end{equation}
Here, $u_i$ sums the log-probability gradients of all generated tokens, including termination. The next theorem justifies using this sampled update for the proposed objective.
\begin{theorem}[Unbiased Gradient Estimation]
\label{thm:gradient}
For a fixed kernel, decoder, and parameter-independent valid support, the independent on-policy estimator in Eqn.~\eqref{eq:gradient} satisfies $\E[\widehat G]=\nabla_\theta\Sc(\pi_\theta,s^*)$.
\end{theorem}

\noindent\textbf{Interpretation.}
Theorem~\ref{thm:gradient} connects the preceding responses to Propositions~\ref{prop:severity} and~\ref{prop:serialization} to an implementable training update. The coefficients $\alpha_i$ are computed from complete decoded structures, so they retain the geometric comparisons used by the score rather than replacing them with exact-token matches. The estimator follows the gradient of the objective whose representation invariance and geometric tolerance were established above. 

\vspace{1mm}
\noindent\textbf{Learning Procedure.}
We jointly optimize \method\ and supervised fine-tuning (SFT) to combine geometric supervision with instruction-conditioned response learning.
The SFT term provides teacher-forced supervision on the annotated response, reinforcing adherence to the input instruction and the required output format.
The joint training objective is defined as $\mathcal L_{\mathrm{joint}}
=\Sc(P_\theta,y^*)+\lambda\mathcal L_{\mathrm{SFT}}$, 
where $\mathcal L_{\mathrm{SFT}}=-\log\pi_\theta(s^*\mid x)$ and $\lambda>0$ controls its contribution.
Algorithm~\ref{alg:train} in Appendix \ref{app:implementation} estimates the gradient of the geometric score $\Sc(P_\theta,y^*)$ using the scalar surrogate
\begin{equation}
\footnotesize
L_{\mathrm{grad}}=\frac{2}{M}\sum_{i=1}^M
\sg(\alpha_i)\log\pi_\theta(S_i\mid x),
\label{eq:autograd}
\end{equation}
where $\sg$ stops gradients through the sampled coefficients.
We combine this surrogate with the teacher-forced SFT loss,
\begin{equation}
\footnotesize
L_{\mathrm{train}}
=L_{\mathrm{grad}}+\lambda\mathcal L_{\mathrm{SFT}}.
\label{eq:joint-surrogate}
\end{equation}

%% file: tables/referring_object_detection.tex
\begin{table*}[!t]
    \centering
    \caption{\textbf{Evaluation results (\%) on object detection and referring expression comprehension benchmarks.}}
    \vspace{-3mm}    
\setlength{\tabcolsep}{1pt}
\renewcommand{\arraystretch}{0.9}
    \resizebox{0.98\textwidth}{!}{
\begin{tabular}{@{}l@{\hspace{12pt}}*{3}{C{1.3cm}}@{\hspace{12pt}}*{3}{C{1.3cm}}@{\hspace{12pt}}*{3}{C{1.3cm}}@{\hspace{12pt}}*{3}{C{1.3cm}}@{\hspace{12pt}}*{3}{C{1.3cm}}@{}}
\toprule
\multirow{2}{*}{\textbf{Method}}
& \multicolumn{3}{c}{\textbf{COCO (F1@IoU)}}
& \multicolumn{3}{c}{\textbf{RefCOCOg/val (F1@IoU)}}
& \multicolumn{3}{c}{\textbf{RefCOCOg/test (F1@IoU)}}
& \multicolumn{3}{c}{\textbf{HumanRef (F1@IoU)}}
& \multicolumn{3}{c}{\textbf{VisDrone (F1@IoU)}} \\
\cmidrule(lr){2-4}
\cmidrule(lr){5-7}
\cmidrule(lr){8-10}
\cmidrule(lr){11-13}
\cmidrule(lr){14-16}
& \textbf{0.5} & \textbf{0.95} & \textbf{Mean}
& \textbf{0.5} & \textbf{0.95} & \textbf{Mean}
& \textbf{0.5} & \textbf{0.95} & \textbf{Mean}
& \textbf{0.5} & \textbf{0.95} & \textbf{Mean}
& \textbf{0.5} & \textbf{0.95} & \textbf{Mean} \\
\midrule
DeepSeek-VL2-Small~\cite{wu2024deepseek-vl} & 60.9 & 14.9 & 45.9 & 92.4 & 45.6 & 81.4 & 91.8 & 47.0 & 81.6 & 72.0 & 46.5 & 64.7 & 35.8 & 1.7 & 23.3 \\
DeepSeek-VL2-Tiny~\cite{wu2024deepseek-vl} & 38.2 & 8.1 & 26.3 & 67.4 & 16.1 & 50.5 & 69.3 & 16.9 & 52.1 & 39.1 & 16.9 & 31.4 & 4.3 & 0.1 & 1.8 \\
MiMo-VL-7B~\cite{yue2025mimovl} & 56.5 & 6.7 & 35.9 & 84.9 & 14.4 & 65.3 & 84.6 & 14.9 & 65.5 & 77.6 & 26.4 & 63.4 & 27.7 & 0.3 & 14.3 \\
OVIS2.5-9B~\cite{lu2025ovis25} & 51.6 & 8.2 & 34.6 & 88.8 & 23.5 & 72.1 & 88.7 & 24.2 & 72.6 & 73.1 & 12.4 & 52.8 & 15.8 & 0.1 & 6.5 \\
OVIS2.5-2B~\cite{lu2025ovis25} & 56.2 & 10.3 & 38.7 & 87.4 & 29.3 & 73.4 & 87.6 & 30.5 & 73.8 & 70.6 & 12.3 & 50.0 & 21.0 & 0.1 & 9.2 \\
Qwen2.5-VL-3B~\cite{bai2025qwen25vl} & 64.7 & 15.0 & 47.6 & 83.5 & 30.7 & 69.2 & 83.8 & 31.8 & 70.1 & 66.7 & 46.8 & 60.5 & 31.5 & 1.9 & 20.4 \\
Qwen2.5-VL-7B~\cite{bai2025qwen25vl} & 64.0 & 12.6 & 45.7 & 86.2 & 27.2 & 70.0 & 85.7 & 28.4 & 70.4 & 72.9 & 42.9 & 64.1 & 34.5 & 1.6 & 21.7 \\
Qwen3-VL-4B~\cite{bai2025qwen3vl}& 63.0 & 14.2 & 46.1 & 88.0 & 34.0 & 74.7 & 87.6 & 33.9 & 74.6 & 77.7 & 54.9 & 71.1 & 42.3 & 1.4 & 26.0 \\
Qwen3-VL-8B~\cite{bai2025qwen3vl} & 62.8 & 14.0 & 45.7 & 88.6 & 33.4 & 74.9 & 88.6 & 33.8 & 75.2 & 78.6 & 55.7 & 72.0 & 42.8 & 1.4 & 25.8 \\
SEED1.5-VL~\cite{guo2025seed15vl} & 71.3 & 14.3 & 51.4 & 84.7 & 30.9 & 71.9 & 85.2 & 32.1 & 73.2 & \textbf{88.2} & 60.0 & 81.6 & 55.9 & 0.6 & 27.4 \\
Rex-Omni-3B-SFT~\cite{jiang2026rexomni} & 68.2 & 15.8 & 50.4 & 84.9 & 34.2 & 71.7 & 85.2 & 35.2 & 72.4 & 83.3 & 64.3 & 77.9 & 55.6 & 1.9 & 32.4 \\
Rex-Omni-3B~\cite{jiang2026rexomni} & 72.0 & 15.9 & 52.9 & 86.6 & 35.3 & 73.6 & 86.8 & 36.6 & 74.3 & 85.4 & 65.4 & 79.9 & 61.6 & 1.5 & 35.8 \\
LocateAnything-3B~\cite{wang2026locateanything} & 70.1 & 19.3 & 54.7 & 88.6 & 41.5 & 76.7 & 88.8 & {43.4} & 77.6 & 82.9 & 68.8 & 78.7 & 63.0 & 3.2 & 39.9 \\
\midrule
{Ours + Qwen3-VL 4B} & 74.0 & 24.0 & 58.6 & 92.6 & 48.5 & 82.2 & 92.7 & \textbf{48.3} & 82.7 & 85.7 & 64.9 & 82.6 & 67.4 & \textbf{4.5} & 40.5 \\
\textbf{Ours + Qwen3-VL 8B} & \textbf{74.2} & \textbf{27.6} & \textbf{60.4} & \textbf{93.5} & \textbf{48.9} & \textbf{83.3} & \textbf{94.2} & 43.1 & \textbf{83.4} & 87.0 & \textbf{66.0} & \textbf{83.8} & \textbf{69.9} & 4.4 & \textbf{41.8} \\
\bottomrule
\end{tabular}
    }
    \label{tab:referring_detection}
    \vspace{-4mm}
\end{table*}

%% file: sec/4_experiment.tex
\section{Experimental Results}
\label{sec:experiments}

\subsection{Benchmarks, Metrics, and Implementation}

\noindent\textbf{Benchmarks.} We evaluate \method on box prediction, keypoint estimation, and object pointing. 
For box prediction, we use COCO~\cite{lin2014coco}, RefCOCOg
val and test~\cite{mao2016refcocog}, HumanRef~\cite{jiang2025referring_humanref},
and VisDrone~\cite{du2019visdrone}. 
For keypoint estimation, COCO Keypoints evaluates human pose
and AP-10K evaluates animal pose~\cite{lin2014coco,yu2021ap10k}. For
object pointing, we evaluate COCO, VisDrone, HumanRef, and RefCOCOg val/test. 
Following the standard evaluation protocol of Rex-Omni~\cite{jiang2026rexomni}, we report F1@0.50, F1@0.95, and Mean F1 based on IoU for bounding boxes and OKS for keypoints. For object pointing, we report F1@Point, which evaluates whether predicted points fall within the corresponding ground-truth instance masks.
In our experiments, we use the corresponding training split of each benchmark for model training.

\input{tables/visual_pointing}

\input{tables/geometric}

\vspace{0.5mm}
\noindent\textbf{Implementation.}
Our framework is implemented using Qwen3-VL-4B/8B \cite{bai2025qwen3vl}. We jointly optimize the GeoSCORE objective and supervised fine-tuning (SFT), where $\lambda$ controls the contribution of the SFT loss. During training, we sample $M=4$ independent responses per input to estimate the geometric gradient. The models are optimized using AdamW with a learning rate of 2e-5, a batch size of 128, 2 training epochs, $R=16$ and $\lambda = 1$ . We adopt a coordinate quantization resolution of $1{,}000$ and use constrained autoregressive generation to ensure valid geometric outputs. 
Experiments are conducted on 8 NVIDIA A100s.

\subsection{Main Results}

\noindent\textbf{Results on Box Prediction.}
Table~\ref{tab:referring_detection} shows that \method{} with
Qwen3-VL-8B achieves the highest Mean F1 compared to prior methods
across all five evaluation sets: 60.4\% on COCO, 83.3\%/83.4\% on
RefCOCOg validation/test, 83.8\% on HumanRef, and 41.8\% on VisDrone.
These scores exceed the pretrained backbone by 14.7\%, 8.4\%, 8.2\%, 11.8\%, and 16.0\%, respectively. Our model also improves
Mean F1 over LocateAnything-3B by 5.7/1.9\% on COCO/VisDrone
and over DeepSeek-VL2-Small by 1.9/1.8\% on RefCOCOg
validation/test.
At IoU~0.95, our 8B model achieves 27.6\% on COCO, compared with
LocateAnything-3B's 19.3\%. Scaling from 4B to 8B also increases
RefCOCOg test Mean F1 from 82.7\% to 83.4\%.

\vspace{0.5mm}
\noindent\textbf{Results on Keypoint Estimation.}
Table~\ref{tab:keypointing} reports Mean F1 of 33.8\%/35.8\% on
COCO Keypoints and 15.7\%/16.2\% on AP-10K for our 4B/8B models,
exceeding Rex-Omni's 32.6\% and 14.6\%, respectively.
On AP-10K, F1@OKS~0.95 increases from Rex-Omni's 3.0\% to
8.9\%/9.9\%, indicating improved precise keypoint localization.
Relative to their SFT baselines, our 4B/8B models improve Mean F1
by 15.4/21.5\%on COCO and 6.9/15.9\%on AP-10K.
Although the 4B model remains below Rex-Omni at COCO F1@OKS~0.50
(40.4\% versus 44.4\%), the 8B model exceeds it on all six
reported keypoint metrics.

\input{tables/keypointing}

\vspace{0.5mm}
\noindent\textbf{Results on Object Pointing.}
Table~\ref{tab:visual_pointing} shows that our 8B model achieves
F1@Point of 83.8\% on COCO, 63.6\% on VisDrone, and
91.7\%/88.5\% on RefCOCOg validation/test, exceeding Rex-Omni
by 3.3, 4.7, 7.0, and 3.4 points, respectively.
Our 4B model also outperforms Rex-Omni on these four sets.
On HumanRef, both models remain slightly below Rex-Omni's 83.8\%,
achieving 83.4\%/83.7\%.
These results demonstrate competitive pointing performance.

\subsection{Ablation Study}
\label{sec:geoscore_ablations}

We conduct our ablations on RefCOCOg with Qwen3-VL-4B.
and report results on both validation and test. 

\vspace{0.5mm}
\noindent\textbf{Effectiveness of Geometric Supervision for Boxes.}
Table~\ref{tab:ablation} evaluates the contribution of each component.
Geometric configurations sample $M=4$ responses per input and use
the normalized coordinate discrepancy
$d(y,z)=\|c(y)-c(z)\|_2$.
We compare the target-only objective
$D(P,y^*)=\mathbb E_Y d(Y,y^*)$ with the reference-free score
$\Sc(P,y^*)=D(P,y^*)-\tfrac12\mathbb E_{Y,Y'}d(Y,Y')$
and the task-loss-profile construction.
SFT alone achieves Mean F1 of 74.1\%/74.5\% on RefCOCOg
validation/test.
Meanwhile, joint GeoSCORE and SFT achieve 81.1\%/79.4\%
with the reference-free construction and 82.2\%/82.7\%
with the profile construction.
The profile improves Mean F1 over SFT by 8.1/8.2\%,
with larger gains at IoU~0.95 (14.8/13.0\%) than at
IoU~0.50 (4.3/4.6\%).
Figure \ref{fig:qualitative} further illustrates the benefit of our geometry-aware supervision.

\vspace{0.5mm}
\noindent\textbf{Effectiveness of the Pairwise Correction.}
To isolate the pairwise correction, we compare
$D{+}\lambda\mathcal L_{\mathrm{SFT}}$ with
$\Sc{+}\lambda\mathcal L_{\mathrm{SFT}}$ using the same Euclidean
discrepancy, SFT weight, and rollout count.
As in Table~\ref{tab:ablation}, the complete score increases Mean F1 from 76.3\%/76.3\%
to 81.1\%/79.4\% and F1@IoU~0.95 from 37.9\%/38.5\%
to 45.0\%/42.2\%.
Without SFT, it also exceeds the target-only objective by
0.6/1.6\% in Mean F1.
These comparisons support a central component of \method{}:
accounting for relationships among generated structures provides
a benefit beyond independently penalizing their distances to
the annotation.

\vspace{0.5mm}
\noindent\textbf{Contribution of Supervised Fine-Tuning (SFT).}
Adding SFT to reference-free GeoSCORE improves Mean F1 from
76.0\%/75.7\% to 81.1\%/79.4\%, with corresponding
F1@IoU~0.95 gains of 7.4/6.5 points.
SFT supplies teacher-forced supervision on the annotated response,
complementing the geometric feedback on sampled predictions.
Importantly, neither SFT alone nor pure geometric training matches
their joint performance.
This supports our joint learning design, which combines
instruction-conditioned response supervision with geometry-aware
scoring to improve referring-expression localization.

\vspace{0.5mm}
\noindent\textbf{Effect of the Score Construction.}
The final two rows of Table~\ref{tab:ablation} compare the two
GeoSCORE constructions using the same Euclidean discrepancy,
SFT weight, and rollout count.
The profile uses $R=16$ fresh reference boxes sampled uniformly
from valid boxes, independently of the predictions and target.
It achieves 82.2\%/82.7\% Mean F1, exceeding the reference-free
construction by 1.1/3.3\%, with further gains of
3.5/6.1\% at IoU~0.95.
These results support the effectiveness of representing each
prediction through its geometric relationships to reference
structures.

\vspace{0.5mm}
\noindent\textbf{Tolerance to Geometric Errors.}
Table~\ref{tab:gs_probe} evaluates geometric sensitivity on COCO (we choose COCO since RefCOCOg only has one target box per image).
For the reported predictions with the same annotated-sequence
likelihood, increasing the normalized coordinate discrepancy
from 0.0552 to 0.4972 leaves CE unchanged at 0.223, whereas
the reference-free GeoSCORE increases from 0.0022 to 0.0199.
These results illustrate the limitation in
Proposition~\ref{prop:severity}: identical target likelihood
does not distinguish the magnitude of localization errors.
In contrast, \method{} provides a learning signal that reflects
the discrepancy between decoded predictions and annotations,
consistent with Lemma~\ref{lem:energy}.
The RefCOCOg results in Table~\ref{tab:ablation} further
demonstrate the effectiveness of geometric training.
Joint reference-free GeoSCORE achieves 45.0\%/42.2\%
F1@IoU~0.95 on validation/test, compared with 33.7\%/35.3\%
for SFT.
Together, these evaluations demonstrate
geometric sensitivity of the score and improved precise
localization.

\input{tables/tollerance}

\input{figures/qualitative}

\vspace{0.5mm}
\noindent\textbf{Equivalence of Box Representations.}
We evaluate representation equivalence on COCO, where different
box orderings can describe the same detection set.
For the equivalent correct outputs in Table~\ref{tab:gs_probe},
CE changes from 0.223 to 1.609 with the annotated-sequence
probability, whereas GeoSCORE remains zero.
This illustrates how Theorem~\ref{thm:proper} addresses
Proposition~\ref{prop:serialization}: the geometric objective
recognizes identical decoded structures without requiring
a particular output ordering.
Our COCO results in Table~\ref{tab:referring_detection} also confirm of the effectiveness. Our 4B and 8B models achieve Mean F1 of 58.6\% and 60.4\%, improving their pretrained counterparts by 12.5\% and 14.7\%, respectively. 
Our results demonstrate representation invariance
of the geometric score.

\vspace{0.5mm}
\noindent\textbf{Effect of the SFT Weight.}
Table~\ref{tab:gs_budget} studies the balance between geometric
and teacher-forced supervision using the profile construction
with $M=4$ and $R=16$.
Among the tested weights, $\lambda=1$ achieves the highest
Mean F1 of 82.2\%/82.7\%, compared with 79.9\%/79.5\%
at $\lambda=0.5$ and 77.9\%/78.7\% at $\lambda=2$.
The same ordering holds at IoU~0.95, where $\lambda=1$
achieves 48.5\%/48.3\%, exceeding 43.8\%/43.0\%
and 41.0\%/40.9\% for the other settings.
These results reinforce the complementary roles of the two
objectives: both decreasing and increasing the SFT contribution
relative to the selected balance reduce performance.

\vspace{0.5mm}
\noindent\textbf{Effect of the Sampling Budget.}
At $\lambda=1$ and $R=16$, increasing the profile construction's
rollout count from $M=2$ to $M=4$ improves Mean F1 from
75.1\%/77.1\% to 82.2\%/82.7\%.
The improvement is particularly pronounced at IoU~0.95,
where F1 increases from 36.6\%/36.0\% to 48.5\%/48.3\%.
These results highlight the importance of the sample budget
when optimizing the distribution-level geometric score.
Increasing to $M=8$ yields the highest Mean F1 of
82.6\%/83.1\%, but adds only 0.4\% per split over
$M=4$, with corresponding IoU~0.95 gains of 0.2\%.
Thus, four rollouts capture most of the observed improvement,
while additional samples offer smaller gains in this sweep.

\input{tables/weights}

%% file: tables/visual_pointing.tex
\begin{table}[!b]
    \centering
    \vspace{-4mm}
    \caption{\textbf{Evaluation results on visual pointing benchmarks.}}
    \vspace{-3mm}
    \setlength{\tabcolsep}{3pt}
\renewcommand{\arraystretch}{1.1}
    \resizebox{1.0\linewidth}{!}{
\begin{tabular}{@{}lccccc@{}}
\toprule
\multirow{2}{*}{\textbf{Method}} & \textbf{COCO} & \textbf{VisDrone} & \textbf{HumanRef} & \textbf{RefCOCOg/val} & \textbf{RefCOCOg/test} \\
 & \textbf{F1@Point} & \textbf{F1@Point} & \textbf{F1@Point} & \textbf{F1@Point} & \textbf{F1@Point} \\
 \midrule
OVIS2.5-9B~\cite{lu2025ovis25} & 72.6 & 18.8 & 62.3 & 85.0 & 84.5 \\
OVIS2.5-2B~\cite{lu2025ovis25} & 73.4 & 23.8 & 72.5 & 83.1 & 83.1 \\
Qwen2.5-VL-3B~\cite{bai2025qwen25vl} & 65.9 & 13.9 & 64.1 & 77.4 & 77.8 \\
Qwen2.5-VL-7B~\cite{bai2025qwen25vl} & 61.1 & 14.2 & 65.1 & 78.9 & 79.4 \\
Molmo-7B-D~\cite{deitke2025molmo} & 77.3 & 29.2 & 70.0 & 83.7 & 83.6 \\
SEED1.5-VL~\cite{guo2025seed15vl} & 78.2 & 56.7 & 83.1 & 83.6 & 84.2 \\
Rex-Omni-3B-SFT~\cite{jiang2026rexomni} & 76.0 & 49.5 & 82.1 & 83.3 & 83.9 \\
Rex-Omni-3B~\cite{jiang2026rexomni} & 80.5 & 58.9 & 83.8 & 84.7 & 85.1 \\
\midrule
{Ours + Qwen3-VL 4B} & 81.1 & 61.8 & 83.4 & 91.1 & 87.9 \\
\textbf{Ours + Qwen3-VL 8B} & \textbf{83.8} & \textbf{63.6} & \textbf{83.7}  & \textbf{91.7} & \textbf{88.5} \\
\bottomrule
\end{tabular}
}
    
    \label{tab:visual_pointing}
\end{table}

%% file: tables/geometric.tex
\begin{table}[!t]
\centering
\renewcommand{\arraystretch}{1.1}
\caption{\textbf{Effectiveness of geometric supervision for boxes.}
}
\vspace{-3mm}
\label{tab:ablation}
\resizebox{1.0\linewidth}{!}{
\begin{tabular}{
    @{}l
    @{\hspace{9pt}}*{3}{C{1.3cm}}
    @{\hspace{9pt}}*{3}{C{1.3cm}}
    @{}
}
\toprule
\multirow{2}{*}{\textbf{Training Objective}}
& \multicolumn{3}{c}{\textbf{RefCOCOg val (F1@IoU)}}
& \multicolumn{3}{c}{\textbf{RefCOCOg test (F1@IoU)}} \\
\cmidrule(lr){2-4}
\cmidrule(lr){5-7}
& \textbf{0.5} & \textbf{0.95} & \textbf{Mean}
& \textbf{0.5} & \textbf{0.95} & \textbf{Mean} \\
\midrule
Pretrained                                           & 88.0 & 34.0 & 74.7 & {87.6} & {33.9} & {74.6} \\
SFT                                                  & 88.3 & 33.7 & 74.1 & 88.1                     & 35.3                     & 74.5                     \\
\midrule
Expected task loss $D$                               & 88.8 & 35.9 & 75.4 & 88.3                     & 33.7                     & 74.1                     \\
$\Sc$ (Euclidean)                                    & 88.8 & 37.6 & 76.0 & 88.6                     & 35.7                     & 75.7                     \\
\midrule
$D+\lambda\mathcal L_{\mathrm{SFT}}$                 & 89.5 & 37.9 & 76.3 & 88.6                     & 38.5                     & 76.3                     \\
$\Sc+\lambda\mathcal L_{\mathrm{SFT}}$   (Euclidean) & 92.0 & 45.0 & 81.1 & 91.0                     & 42.2                     & 79.4                     \\
$\Sc+\lambda\mathcal L_{\mathrm{SFT}}$   (Profile)   & \textbf{92.6} & \textbf{48.5} & \textbf{82.2} & \textbf{92.7}                     & \textbf{48.3}                     & \textbf{82.7}                    \\
\bottomrule
\end{tabular}
}
\vspace{-4mm}
\end{table}

%% file: tables/keypointing.tex
\begin{table}[!b]
    \centering
    \vspace{-4mm}
    \caption{\textbf{Evaluation results for keypoint estimation.}
    }
    \vspace{-3mm}
    \renewcommand{\arraystretch}{1.1}
    \setlength{\tabcolsep}{3pt}
    \resizebox{1.0\linewidth}{!}{
\begin{tabular}{@{}l@{\hspace{9pt}}*{3}{C{1.3cm}}@{\hspace{9pt}}*{3}{C{1.3cm}}@{}}
\toprule
\multirow{2}{*}{\textbf{Method}} & \multicolumn{3}{c}{%
    \makebox[3.0cm][c]{\textbf{COCO Keypoint (F1@OKS)}}}
& \multicolumn{3}{c}{%
    \makebox[3.0cm][c]{\textbf{AP10K Keypoint (F1@OKS)}}} \\
\cmidrule(lr){2-4} \cmidrule(lr){5-7} 
& \textbf{0.5} &\textbf{0.95} & \textbf{Mean} & \textbf{0.5} & \textbf{0.95} & \textbf{Mean} \\ 
\midrule
Qwen3-VL-4B~\cite{bai2025qwen3vl} & 33.3 & 15.9 & 24.4 & 5.6 & 0.5 & 2.8 \\
Qwen3-VL-8B~\cite{bai2025qwen3vl} & 32.4 & 15.2 & 23.6 & 0.2 & 0.0 & 0.1 \\
Rex-Omni-SFT~\cite{jiang2026rexomni}  & 39.9	& 17.5	& 29.3	& 27.4	& 2.2	& 13.0 \\
Rex-Omni~\cite{jiang2026rexomni}  & 44.4	& 17.9	& 32.6	& 30.1	& 3.0	& 14.6 \\
\midrule
Qwen3-VL-4B+SFT & 20.4 & 15.1 & 18.4 & 18.2 & 1.5 & 8.8 \\
Qwen3-VL-8B+SFT & 14.8 & 13.5 & 14.3 & 0.7 & 0.1 & 0.3 \\
{Ours + Qwen3-VL 4B} & 40.4 & 18.5 & 33.8 & 30.5 & 8.9 & 15.7 \\
\textbf{Ours + Qwen3-VL 8B} & \textbf{46.5} & \textbf{18.9} & \textbf{35.8} & \textbf{32.3} & \textbf{9.9} & \textbf{16.2} \\
\bottomrule
\end{tabular}
}
    \label{tab:keypointing}
\end{table}

%% file: tables/tollerance.tex
\begin{table}[!t]
\centering\footnotesize
\caption{\textbf{Geometric tolerance and representation
equivalence.} 
$\Delta$ denotes the normalized Euclidean distance between decoded boxes. CE is measured in natural units.
}
\vspace{-3mm}
\label{tab:gs_probe}
\setlength{\tabcolsep}{7pt}
\begin{tabular}{@{}lccccc@{}}
\toprule
Perturbation Type & $p^*$ & $\Delta$ & CE & $D$ & $\Sc$ \\
\midrule
10-pixel shift & 0.8 & 0.0552 & 0.223 & 0.0110 & 0.0022 \\
30-pixel shift & 0.8 & 0.1657 & 0.223 & 0.0331 & 0.0066 \\
90-pixel shift & 0.8 & 0.4972 & 0.223 & 0.0994 & 0.0199 \\
\midrule
\multirow{2}{*}{Reordered box fields} & 0.8 & 0.0000 & 0.223 & 0.0000 & 0.0000 \\
                                      & 0.2 & 0.0000 & 1.609 & 0.0000 & 0.0000 \\
\bottomrule
\end{tabular}
\vspace{-6mm}
\end{table}

%% file: figures/qualitative.tex
\begin{figure}[b]
    \centering
    \vspace{-4mm}
    \includegraphics[width=\linewidth]{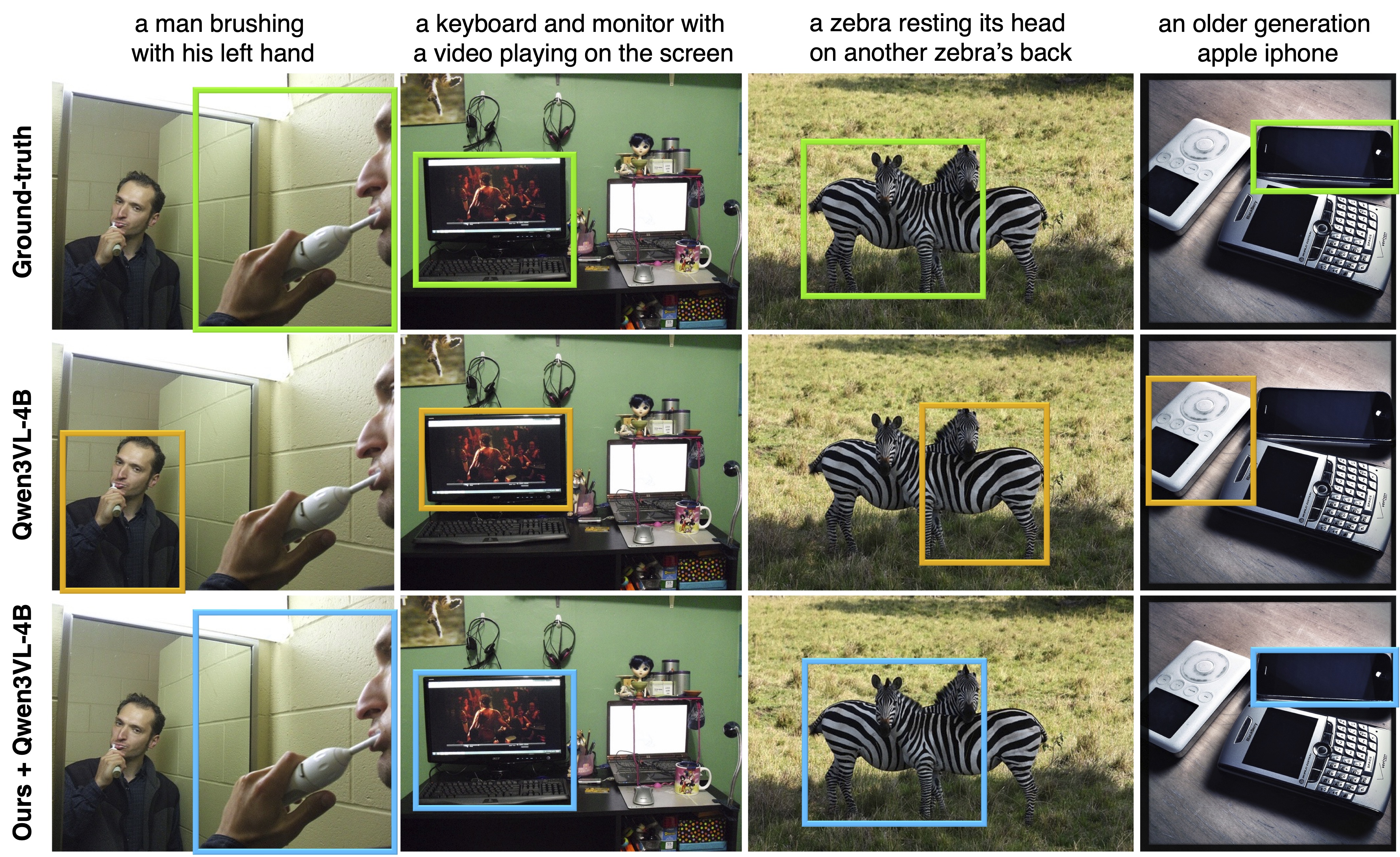}
    \vspace{-6mm}
    \caption{\textbf{Qualitative comparison of visual grounding.}
Rows show ground-truth boxes (green), Qwen3-VL-4B predictions (yellow), and \method{} predictions (cyan).
Compared with the baseline, \method{} more accurately identifies the annotated targets and captures their spatial extents in challenging scenes with reflections, overlapping instances, and similar-looking objects.}
    \label{fig:qualitative}
\end{figure}

%% file: tables/weights.tex
\begin{table}[!t]
\centering
\setlength{\tabcolsep}{1pt}
\renewcommand{\arraystretch}{1.1}
\caption{\textbf{Effect of SFT Weight and Rollout Count on Grounding.}}
\vspace{-3mm}
\label{tab:gs_budget}
\resizebox{1.0\linewidth}{!}{
\begin{tabular}{
    @{}l
    @{\hspace{9pt}}c
    @{\hspace{9pt}}c
    @{\hspace{12pt}}*{3}{C{1.3cm}}
    @{\hspace{12pt}}*{3}{C{1.3cm}}
    @{}
}
\toprule
\multirow{2}{*}{\textbf{Configuration}}
& \multirow{2}{*}{$\boldsymbol{\lambda}$}
& \multirow{2}{*}{$\boldsymbol{M}$}
& \multicolumn{3}{c}{\textbf{RefCOCOg val (F1@IoU)}}
& \multicolumn{3}{c}{\textbf{RefCOCOg test (F1@IoU)}} \\
\cmidrule(lr){4-6}
\cmidrule(lr){7-9}
& & &
\textbf{0.5} & \textbf{0.95} & \textbf{Mean}
& \textbf{0.5} & \textbf{0.95} & \textbf{Mean} \\
\midrule
Pretrained   &  --  & -- & 88.0 & 34.0 & 74.7 & {87.6} & {33.9} & {74.6} \\
SFT     &  --  & --  & 88.3 & 33.7 & 74.1 & 88.1 & 35.3 & 74.5 \\
\midrule
Profile & 0.5 & 4 & 91.4 & 43.8 & 79.9 & 90.8 & 43.0 & 79.5 \\
Profile & 1.0   & 4 & 92.6 & 48.5 & 82.2 & 92.7 & 48.3 & 82.7 \\
Profile & 2.0   & 4 & 90.3 & 41.0 & 77.9 & 90.6 & 40.9 & 78.7 \\
\midrule
Profile & 1.0   & 2 & 88.7 & 36.6 & 75.1 & 90.4 & 36.0 & 77.1 \\
Profile & 1.0   & 8 & \textbf{93.1} & \textbf{48.7} & \textbf{82.6} & \textbf{93.2} & \textbf{48.5} & \textbf{83.1} \\
\bottomrule
\end{tabular}
}
\vspace{-6mm}
\end{table}

%% file: sec/5_conclusion.tex
\section{Conclusions and Limitations}
\label{sec:conclusion}

This paper presented \method, a geometry-aware learning framework for structured visual prediction in LMMs. Unlike conventional token-level supervision, which treats structured predictions as serialized sequences, our approach directly evaluates their decoded geometric representations. We introduced a task-compatible scoring objective that accounts for geometric discrepancies while remaining invariant to equivalent output representations. We further established its theoretical properties and derived an unbiased gradient estimator that enables end-to-end autoregressive learning.
Our experimental results and ablation studies have shown the effectiveness of the proposed approach.

\vspace{0.5mm}
\noindent\textbf{Limitations.}
While our choice of hyperparameters follows theoretical guidance, they impose a notable constraint.   
GeoSCORE also adds computational overhead by sampling multiple responses during training. Although the task-loss-profile construction supports general bounded losses, its implementation requires reference sampling, whereas the more efficient reference-free construction is restricted to compatible distances. 
Extending GeoSCORE to more complex structures and improving sampling efficiency remain promising directions for future research.

%% file: sec/6_appendix.tex
\clearpage
\appendix
\maketitlesupplementary

\section{Proofs Supporting the Proposed Learning Objective}
\label{app:proofs}
\para{Scope and Notation.}
All distributions are conditional on one fixed image and instruction $x$ unless stated otherwise. The accepted sequences have a finite vocabulary and a finite length budget. The decoded space $\Y=g(\Sset_{\mathrm{valid}})$ contains attainable structures, and annotations are assumed to belong to this space. The decoder, task loss, validity constraints, feature map, and reference distribution are fixed with respect to the optimized parameters. The task loss satisfies $0\leq d\leq B$ and $d(y,y)=0$, where $B<\infty$ is an upper bound on the task loss. Additional properties are stated in the results that use them. Throughout, $\phi_d$, $k_d$, and $\Sc$ refer to the feature map, kernel, and score for the construction specified in context. The profile and distance constructions instantiate the same objective form with their respective feature maps.

\para{Complete Decoded Predictions.}
Let $S,S'\sim\pi_\theta(\cdot\mid x)$ be independent complete output sequences. Their decoded predictions are $Y=g(S)$ and $Y'=g(S')$, so $Y,Y'$ are independent draws from $P_\theta=g_\#\pi_\theta$. For referring-expression box prediction, each draw contains all four coordinates of one predicted box. For a keypoint configuration, it contains all indexed joints. Tokens within each sequence retain their autoregressive dependence. The annotation $y^*$ is fixed when evaluating the per-example score.

\subsection{Proof of Proposition~\ref{prop:severity}}
\label{app:severity}
For $\pi_j=(1-\rho)\delta_{s^*}+\rho\delta_{s_j}$ and $s_j\neq s^*$, the target probability is $1-\rho$. Thus, both CE losses equal $-\log(1-\rho)$. Meanwhile,
\begin{equation}
\E_{S\sim\pi_j}\ell_d(S,s^*)
=\rho\,d(g(s_j),g(s^*)),
\end{equation}
since the target's self-loss is zero. Subtracting the two expressions proves Eqn.~\eqref{eq:severity}. \hfill$\square$

\para{Finite-Logit Models.}
The construction describes distributions, including distributions with zero probabilities. A finite-logit softmax can approximate these distributions. Alternatively, mixing the same positive background distribution into both forecasts preserves equal target probability while scaling their nonzero geometric-risk difference. Thus, the geometric indifference is not caused by the use of exact zero probabilities.

\para{Coarse Risk Control from Cross-Entropy.}
For a valid forecast $\pi$,
\begin{equation}
\begin{aligned}
\E_\pi\ell_d(S,s^*)
&=\sum_{s\neq s^*}\pi(s)d(g(s),g(s^*))\\
&\leq B(1-\pi(s^*))\\
&\leq-B\log\pi(s^*).
\end{aligned}
\label{eq:ce-bound-supp}
\end{equation}
The last step uses $1-u\leq-\log u$. Hence, vanishing sequence CE controls bounded task error for a deterministic annotation. Proposition~\ref{prop:severity} states a more specific limitation: equal nonzero likelihood losses do not distinguish the placement of incorrect probability mass in geometric space.

\subsection{Proof of Proposition~\ref{prop:serialization}}
\label{app:serialization}
For $C>0$, define $\pi_C=e^{-C}\delta_{s^*}+(1-e^{-C})\delta_{s'}$. Both supported strings decode to $y^*=g(s^*)$, giving zero task loss. However, $-\log\pi_C(s^*)=C$. \hfill$\square$

The conclusion requires non-injective decoding. It does not apply to a strictly one-to-one canonical encoding. A finite-logit model can approach zero task risk and arbitrarily large serialization loss through positive distributions. The proposed score itself is exactly invariant whenever decoded distributions coincide.

\subsection{Proof of Lemma~\ref{lem:validity}}
\label{app:validity}
Let $\mathcal P_x$ contain all prefixes admitting an accepted completion within the length budget. The initial prefix belongs to $\mathcal P_x$. If $h\in\mathcal P_x$ is unfinished, Eqn.~\eqref{eq:validity} supports only tokens $a$ for which $ha\in\mathcal P_x$. Induction therefore keeps generation in $\mathcal P_x$. At the budget limit, an unfinished prefix cannot admit any completion, and EOS is allowed only for accepted outputs. Every supported complete sequence is consequently valid. \hfill$\square$

The accepted language includes the required geometric constraints, such as positive box area, valid coordinate ranges, and the expected keypoint identities. Any forced termination must also produce an accepted output for the lemma to apply. Downstream geometric evaluation measures the visual accuracy of these valid predictions.

\subsection{Proof of Theorem~\ref{thm:proper}}
\label{app:proper}
\para{Representation Invariance.}
Let $P=g_\#\pi$ denote the decoded distribution. If $g_\#\pi=g_\#\widetilde\pi$, their mean features are identical:
\begin{equation}
\E_{S\sim\pi}\phi_d(g(S))
=\E_{S\sim\widetilde\pi}\phi_d(g(S)).
\end{equation}
Therefore, Eqn.~\eqref{eq:score} gives the same score. Equivalent target strings also have identical target features.

\para{Excess-Score Identity.}
Write $\mu_P=\E_P\phi_d(Y)$ and $\mu_Q=\E_Q\phi_d(Y)$. Expanding around $\mu_Q$ gives
\begin{equation}
\begin{aligned}
\norm{\mu_P-\phi_d(Y)}^2
={}&\norm{\mu_P-\mu_Q}^2
+\norm{\mu_Q-\phi_d(Y)}^2\\
&+2\ip{\mu_P-\mu_Q}{\mu_Q-\phi_d(Y)}.
\end{aligned}
\end{equation}
The last term has zero expectation under $Y\sim Q$. Consequently,
\begin{equation}
\mathcal E_d(P;Q)
=\norm{\mu_P-\mu_Q}^2+\mathcal E_d(Q;Q),
\end{equation}
which proves Eqn.~\eqref{eq:proper}. If the mean embedding is injective, equality holds only when $P=Q$; otherwise the objective identifies the mean representation, not necessarily the full distribution.

\para{Recovery of Task-Loss Profiles.}
For Eqn.~\eqref{eq:profile}, the $i$th component is
\begin{equation}
[\mu_P]_i=\sqrt{\nu_i}\,\E_{Y\sim P}d(a_i,Y)
=\sqrt{\nu_i}\,\Risk(a_i;P).
\end{equation}
Taking the squared norm of $\mu_P-\mu_Q$ gives Eqn.~\eqref{eq:profile-guarantee}. Since every $\nu_i>0$, zero excess implies equality of expected task losses for every reference prediction. Bounded $d$ guarantees finite moments. No symmetry or differentiability of $d$ is needed. \hfill$\square$

\para{Relation to Loss Embeddings.}
The profile is also a concrete loss embedding~\cite{ciliberto2020framework}. With $\psi(a_i)=e_i/\sqrt{\nu_i}$,
\begin{equation}
d(a_i,y)=\ip{\psi(a_i)}{\phi_d(y)}.
\end{equation}
This explains its task compatibility without introducing additional trainable networks. The representation is defined by the evaluation loss itself.

\para{Feature-Mean Identification.}
The theorem identifies the mean of the selected representation. Recovering the full conditional distribution additionally requires an injective mean embedding. Appendix~\ref{app:energy} illustrates how ordinary and squared Euclidean losses induce different scores, including a mean-coordinate ambiguity for the squared loss. The experiments evaluate the accuracy of constrained greedy predictions directly.

\subsection{Proof of Corollary~\ref{cor:tolerance}}
\label{app:tolerance}
With the profile map in Eqn.~\eqref{eq:profile}, let $y\neq z$ and $P_\rho=(1-\rho)\delta_y+\rho\delta_z$. Then
\begin{equation}
\Sc(P_\rho,y)
=\rho^2\sum_i\nu_i[d(a_i,z)-d(a_i,y)]^2.
\end{equation}
If $d$ is a metric, the reverse triangle inequality bounds every absolute difference by $d(y,z)$. Since $\sum_i\nu_i=1$, this gives the upper bound. For the lower bound, retain only $a_i=y$ and $a_i=z$. Zero diagonal and symmetry make their squared differences equal to $d(y,z)^2$, giving
\begin{equation}
\rho^2[\nu(y)+\nu(z)]d(y,z)^2
\leq\Sc(P_\rho,y).
\end{equation}
Together these inequalities prove Eqn.~\eqref{eq:tolerance}. \hfill$\square$

The lower bound becomes weak for small reference weights. It does not imply that every pair of forecasts is ranked solely by its mean geometric error. Its purpose is to establish a concrete tolerance property for the same two-point construction that demonstrates CE's geometric indifference.

\subsection{Proof of Lemma~\ref{lem:energy} for Euclidean Task Losses}
\label{app:energy}
\para{Coordinate Representation.}
For a decoded structure $y$, let $c(y)\in\mathbb R^m$ contain its coordinates with a fixed correspondence for the given input. A single box has four corner coordinates, a point has two coordinates, and a configuration of $J$ indexed keypoints has $2J$ coordinates. Coordinate scaling and joint correspondence are fixed as part of this representation. We consider ordinary Euclidean distance,
\begin{equation}
d(y,z)=\norm{c(y)-c(z)}_2.
\label{eq:euclidean-loss-supp}
\end{equation}
The vector $c(y)$ is formed from the decoded structure, so equivalent serializations produce the same coordinates.

\para{Meaning of the Feature Map.}
In this subsection, $\phi_d:\Y\to\HH$ denotes a fixed feature map whose squared feature distances reproduce Eqn.~\eqref{eq:euclidean-loss-supp},
\begin{equation}
\norm{\phi_d(y)-\phi_d(z)}_{\HH}^{2}
=\norm{c(y)-c(z)}_2.
\label{eq:euclidean-embedding-supp}
\end{equation}
Thus, $\phi_d(y)$ represents the complete box, point, or keypoint configuration in a Hilbert feature space. The following calculation evaluates this representation through coordinate distances, allowing the feature map to remain implicit. This distance embedding and the task-loss profile in Eqn.~\eqref{eq:profile} specify separate instances of the general score.

\para{Why Euclidean Distance Is Admissible.}
A symmetric zero-diagonal loss has negative type if, for every finite collection $y_1,\ldots,y_n$ and real coefficients $\alpha_1,\ldots,\alpha_n$ summing to zero,
\begin{equation}
\sum_{i,j}\alpha_i\alpha_jd(y_i,y_j)\leq0,
\qquad \sum_i\alpha_i=0.
\label{eq:negative}
\end{equation}
The word ``negative'' refers to this weighted sum, while each value of $d$ is nonnegative. For squared coordinate distance, expanding the square gives
\begin{equation}
\begin{split}
&\sum_{i,j}\alpha_i\alpha_j\norm{c(y_i)-c(y_j)}_2^2\\
&\qquad=-2\norm{\sum_i\alpha_i c(y_i)}_2^2\leq0.
\end{split}
\label{eq:coordinate-negative-type}
\end{equation}
The terms containing individual squared norms cancel because $\sum_i\alpha_i=0$. A nonnegative negative-type loss retains this property under powers $q\in(0,1)$. Applying this result with $q=1/2$ establishes negative type for ordinary Euclidean distance. The equivalence between negative type and a squared Hilbert-distance representation then gives Eqn.~\eqref{eq:euclidean-embedding-supp}~\cite{sejdinovic2013equivalence}.

\para{Expansion of the Geometric Score.}
Choose $\phi_d$ satisfying Eqn.~\eqref{eq:distance-embedding} and write $\mu_P=\E_P\phi_d(Y)$. Expanding the first term of Eqn.~\eqref{eq:energy} gives
\begin{equation}
\begin{aligned}
\E_P d(Y,y^*)
={}&\E_P\norm{\phi_d(Y)}^2+\norm{\phi_d(y^*)}^2\\
&-2\ip{\mu_P}{\phi_d(y^*)}.
\end{aligned}
\end{equation}
For independent complete predictions $Y,Y'\sim P$,
\begin{equation}
\frac12\E_{P\otimes P}d(Y,Y')
=\E_P\norm{\phi_d(Y)}^2-\norm{\mu_P}^2.
\end{equation}
Subtracting cancels $\E_P\norm{\phi_d(Y)}^2$ and leaves
\begin{equation}
\norm{\mu_P-\phi_d(y^*)}^2=\Sc(P,y^*).
\end{equation}
This establishes Eqn.~\eqref{eq:energy} for the distance-based instance of Eqn.~\eqref{eq:score}. Its excess-score identity follows from Theorem~\ref{thm:proper}.

\para{Response to a Displaced Prediction.}
For $P_\rho=(1-\rho)\delta_y+\rho\delta_z$, the target discrepancy is $\rho d(z,y)$ and the pairwise expectation is $2\rho(1-\rho)d(z,y)$. Subtracting half of the latter gives
\begin{equation}
\Sc(P_\rho,y)=\rho^2d(z,y)
=\rho^2\norm{c(z)-c(y)}_2.
\label{eq:euclidean-tolerance-supp}
\end{equation}
At a fixed incorrect probability $\rho$, the score increases with the Euclidean displacement of the complete prediction. This proves the remaining statement of Lemma~\ref{lem:energy}. \hfill$\square$

\para{Role of the Pairwise Correction.}
The expected prediction-to-target loss alone gives the population criterion
\begin{equation}
\E_{Y^*\sim Q}\E_{Y\sim P}d(Y,Y^*)
=\sum_y P(y)\Risk(y;Q).
\end{equation}
It is linear in $P$ and admits an optimum concentrated on a loss-minimizing structure. The pairwise correction produces the squared feature-mean discrepancy established above, making the criterion a proper score for the selected representation.

\para{Distinction from Squared Euclidean Loss.}
Choosing $d(y,z)=\norm{c(y)-c(z)}_2^2$ permits the map $\phi_d(y)=c(y)$. In this case, the same calculation reduces the score to
\begin{equation}
\Sc(P,y^*)=\norm{\E_{Y\sim P}c(Y)-c(y^*)}_2^2.
\label{eq:squared-euclidean-mean}
\end{equation}
It therefore identifies only the mean coordinate vector. For example, suppose two valid point predictions satisfy $c(y_\pm)=c(y^*)\pm v$ with $v\neq0$. The forecast $P=\tfrac12\delta_{y_-}+\tfrac12\delta_{y_+}$ has the correct mean and receives zero score under the squared loss. Under ordinary Euclidean distance, its score is $\tfrac12\norm{v}_2>0$. The Euclidean specialization in Eqn.~\eqref{eq:euclidean-loss-supp} uses the ordinary norm.

\para{Admissibility of Other Task Losses.}
For a symmetric, zero-diagonal task-loss matrix $D$ on a finite structure space, the excess population value of the direct energy formula is
\begin{equation}
\mathcal E_d(P;Q)-\mathcal E_d(Q;Q)
=-\frac12(P-Q)^\top D(P-Q).
\end{equation}
It is nonnegative for every $P,Q$ exactly when $D$ is conditionally negative semidefinite. For necessity, any nonzero zero-sum vector can be written as a positive multiple of $P-Q$ by normalizing its positive and negative parts. Thus, applying the direct energy formula to another task loss requires its own negative-type justification. The general profile construction applies to arbitrary bounded task losses, including asymmetric losses.

\para{Kernel Implementation.}
For a loss satisfying Eqn.~\eqref{eq:negative}, fix a base structure $y_0$ and define
\begin{equation}
k_d(y,z)
=\frac12[d(y,y_0)+d(z,y_0)-d(y,z)].
\label{eq:distance-kernel}
\end{equation}
To verify positive semidefiniteness, append minus the sum of arbitrary kernel coefficients as the coefficient of $y_0$ and apply Eqn.~\eqref{eq:negative}. The resulting quadratic form is nonnegative. Its feature differences realize $d$, so Eqn.~\eqref{eq:kernel-score} equals Eqn.~\eqref{eq:energy}. This supplies a fixed kernel for Algorithm~\ref{alg:train}. Direct computation through Eqn.~\eqref{eq:energy} evaluates only distances between predictions and the annotation, and between independent predictions.

\subsection{Proof of Theorem~\ref{thm:gradient}}
\label{app:gradient}
For a parameter-independent function $f$ and supported finite sequence set,
\begin{equation}
\nabla_\theta\E_{S\sim\pi_\theta}f(S)
=\E_{S\sim\pi_\theta}[f(S)\nabla_\theta\log\pi_\theta(S)].
\label{eq:score-trick}
\end{equation}
Let $u(S)=\nabla_\theta\log\pi_\theta(S)$ and $Y=g(S)$. Both draws in the pairwise kernel term depend on $\theta$:
\begin{equation}
\begin{aligned}
\nabla_\theta\E_{S,S'}k_d(Y,Y')
&=\E[k_d(Y,Y')(u(S)+u(S'))]\\
&=2\E[k_d(Y,Y')u(S)].
\end{aligned}
\end{equation}
The second equality follows from independence and kernel symmetry. The target-only term has zero derivative. Thus,
\begin{equation}
\nabla_\theta\Sc
=2\E_{S,S'}[(k_d(Y,Y')-k_d(Y,y^*))u(S)].
\label{eq:exact-gradient}
\end{equation}
For every $i$, the samples $j\neq i$ independently estimate the conditional pairwise expectation given $S_i$. Averaging their coefficients and then averaging over $i$ yields Eqn.~\eqref{eq:gradient} with the same expectation. \hfill$\square$

\para{Complete-Sequence Gradients.}
For variable-length outputs, the sequence includes its termination event:
\begin{equation}
u_i=\sum_{t=1}^{|S_i|}\nabla_\theta
\log\pi_\theta(S_{i,t}\mid S_{i,<t},x).
\end{equation}
The realized length is not a free normalization factor. Replacing $u_i$ by $u_i/|S_i|$ generally changes the expected gradient. A deterministic global scaling is different from sample-dependent length normalization.

\para{Unbiased Score for Reporting.}
The numerical objective is estimated with the U-statistic
\begin{equation}
\begin{aligned}
\widehat{\Sc}={}&\frac{1}{M(M-1)}\sum_{i\neq j}k_d(Y_i,Y_j)\\
&-\frac2M\sum_i k_d(Y_i,y^*)+k_d(y^*,y^*).
\end{aligned}
\label{eq:unbiased-score}
\end{equation}
Its expectation equals the exact score for this example. An individual estimate can be negative even though the exact score is nonnegative; clipping introduces bias. This statistic is not the autograd surrogate in Eqn.~\eqref{eq:autograd}. Including diagonal pairs instead gives a finite-sample V-statistic with a different expectation. A separately drawn reporting batch can be used; independence from the update batch is not needed merely for unbiasedness.

\para{Direct-Distance Gradient.}
For an admissible distance loss, the same reasoning applied to Eqn.~\eqref{eq:energy} gives
\begin{equation}
\widehat{\nabla_\theta\Sc}
=\frac1M\sum_i
\left[d(Y_i,y^*)-\frac1{M-1}\sum_{j\neq i}d(Y_i,Y_j)\right]u_i.
\end{equation}
This is an alternative estimator of the distance-instantiated objective. It need not equal the centered-kernel estimator for each realized batch, although both are unbiased for the same gradient. Neither requires differentiation through the geometric evaluator or a learned reward/value model.

\section{Learning Procedure}
\label{app:implementation}

\begin{algorithm}[b]
\caption{Joint GeoSCORE and SFT update for Eqn.~\eqref{eq:joint-surrogate}}
\label{alg:train}
\small
\begin{algorithmic}[1]
\Require Input $x$, annotation $s^*$, policy $\pi_\theta$, decoder $g$, fixed task kernel $k_d$, sample count $M\geq2$, SFT weight $\lambda>0$
\State Sample independent sequences $S_{1:M}$ with Eqn.~\eqref{eq:validity}.
\State Decode $Y_i=g(S_i)$ and $y^*=g(s^*)$.
\State Evaluate $k_d(Y_i,y^*)$ and $k_d(Y_i,Y_j)$ for $i\neq j$.
\State Compute $\alpha_i$ using Eqn.~\eqref{eq:coefficient}.
\State Recompute $\log\pi_\theta(S_i\mid x)$ under the same policy.
\State Form $L_{\mathrm{grad}}$ using Eqn.~\eqref{eq:autograd}.
\State Compute $\mathcal L_{\mathrm{SFT}}=-\log\pi_\theta(s^*\mid x)$ by teacher forcing.
\State Form $L_{\mathrm{train}}=L_{\mathrm{grad}}+\lambda\mathcal L_{\mathrm{SFT}}$.
\State Update $\theta$ by descending $\nabla_\theta L_{\mathrm{train}}$.
\end{algorithmic}
\end{algorithm}